\documentclass{midl} 
\usepackage{booktabs,array}
\usepackage{float}
\usepackage{placeins}
\usepackage{todonotes}

\graphicspath{{figs/}}

\jmlrvolume{-- Under Review}
\jmlryear{2027}
\jmlrworkshop{Full Paper -- MIDL 2027 submission}
\editors{Under Review for MIDL 2027}

\title[Do Foundation Models Converge to the Same Representation of Fetal Ultrasound?]{Do Foundation Models Converge to the Same Representation of Fetal Ultrasound?}
\midlauthor{\Name{Tiago Cortinhal\nametag{$^{1}$}} \Email{tiagofilipe.fernandes@usc.es}\\
\Name{C\'esar D\'{\i}az-Parga\nametag{$^{1}$}} \Email{cesardiaz.parga@usc.es}\\
\Name{Marta Nu\~nez-Garcia\nametag{$^{1}$}} \Email{martanunez.garcia@usc.es}\\
\Name{Gabriel Bernardino\nametag{$^{2}$}} \Email{gabriel.bernardino@upf.edu}\\
\addr $^{1}$ Centro Singular de Investigaci\'on en Tecnolox\'{\i}as Intelixentes (CiTIUS),
Universidade de Santiago de Compostela, 15782, Santiago de Compostela, Spain\\
\addr $^{2}$ BCNMedtech, Department of Engineering, Universitat Pompeu Fabra, 122-140 Tanger Street, Barcelona, 08018, Catalunya, Spain
}

\begin{document}
\maketitle

\begin{abstract}
Foundation models enable high accuracy in data-scarce medical image analysis by providing rich image representations learned from large datasets, often outside the target imaging modality. Despite their rapid proliferation, evaluations focus on downstream accuracy and not on what the models represent or whether different models learn consistent representations. The Platonic Representation Hypothesis holds that models trained with different objectives and data converge towards a shared representation as they grow in scale and capability, but fetal ultrasound differs from natural images in its noise and fine anatomical structures, raising the question of whether this convergence holds in fetal ultrasound. We compare the frozen representations of 18 public foundation models, spanning diverse architectures, pretraining objectives and pretraining data, on four public fetal ultrasound cohorts, using global (centred kernel alignment, CKA) and local (CKNNA) measures of representational similarity. Although the models achieve comparable accuracy in plane classification and head segmentation, and the two models pretrained on fetal ultrasound are more accurate only on the finer brain sub-planes, their representations agree only partially, with a mean calibrated similarity of 0.41 globally and 0.17 locally, more associated with the pretraining data than with the objective. Convergence in task performance therefore does not imply convergence in representation, and the representation of a new model should be examined alongside its accuracy.
Code and results are available at \url{github.com/TiagoCortinhal/fetal-ultrasound-representation-analysis}.
\end{abstract}


\section{Introduction}

Deep learning has shown strong performance in medical image analysis \cite{litjens}, but its use has typically been limited by the high computational cost of training and the need for very large annotated datasets \cite{willemink, sevilla, jin}. Foundation models reduce both training costs and the number of labels required for a new task, since a single model pretrained on a large dataset can be adapted to many tasks with only limited data \cite{fmreview}. Because medical imaging modalities have distinct textures and features, there is a strong case for modality-specific foundation models. However, building one requires a large collection of images from that modality, which is often not publicly available. Therefore, models pretrained on natural images are widely used in medical image analysis.

Fetal ultrasound is widely used in clinical practice \cite{isuog_biometry}, yet few publicly available datasets exist. The foundation models currently proposed for general and fetal ultrasound \cite{usfm,ultrasam,mofo,fetalclip,ultradino} differ widely in their architectures and training objectives, as do the natural-image models commonly applied to ultrasound \cite{dinov2, clip, sam}. Accuracy on a few standard downstream tasks does not show what a model has learned, since a model can reach high accuracy by relying on shortcuts, i.e.\ features that predict the label in the evaluation data without capturing the intended task \cite{geirhos_shortcut}, as shown for the detection of COVID-19 on chest radiographs \cite{degrave_shortcut}. Knowing whether different models learn similar representations matters for any model, and even more so as these models multiply, since the flaws of a shared representation are inherited by every model adapted from it \cite{bommasani}.
Nevertheless, a new model is still compared with existing ones solely by its accuracy on a few downstream tasks \cite{fetalclip,ultradino,barrientos} and not by what its representation has learned.


Whether models with different pretraining data, objectives, and architectures learn different representations remains an open question.
The Platonic Representation Hypothesis \cite{prh} states that neural networks trained with different objectives, on different data, and in different modalities, converge towards a shared statistical model of reality in their representations.
\citet{prh} support it with the observation that, as vision and language models become larger and more accurate, the nearest neighbours of an image in one model increasingly coincide with its nearest neighbours in another.
Whether the convergence holds across models with different architectures is not fully established, and the models compared in this study span convolutional, transformer, and diffusion architectures. 
The evidence for the hypothesis comes from natural images and text \cite{prh}. Under this hypothesis, the representation of a new model for fetal ultrasound would be expected to resemble those of existing models.
Fetal ultrasound images are, however, scarce in the pretraining data for general models, so these models represent them without having learned their statistics.
\citet{groger} also report that part of this convergence disappears once each similarity score is compared with a permutation reference.

In this paper, we compare 18 released models with frozen weights, pretrained on natural, biomedical, and ultrasound images, on the three biometric planes of fetal ultrasound, by the similarity of their representations, calibrated against a permutation reference \cite{groger}, and by the errors of heads trained on these representations.
We release the embeddings of the 18 models across four publicly available cohorts, along with a script that places a new model among them based solely on its embeddings.
We find that the 18 models reach a similar accuracy and fail on the same images more often than models with independent errors would. 
Their representations agree only partially and are more similar when two models share the category of pretraining data, while no difference is detected for a shared objective or for pretraining on ultrasound. A combination of the models improves on the most accurate one, indicating that part of the information they hold is not shared across all models.
Two models with more similar representations also share more errors, most clearly when few patients are labelled.

\section{Methods}
Figure~\ref{fig:overview} shows the overall methodology of this paper.
\subsection{Datasets}
\label{sec:data}
We restrict the study to the three common biometric planes, i.e.\ the planes of the fetal head, abdomen, and femur on which fetal size is measured.
The four public cohorts are FETAL PLANES \cite{fetalplanes}, HC18 \cite{hc18}, UCL \cite{divece}, and the African cohort \cite{african}, with their countries and the numbers of images and patients shown in Figure~\ref{fig:overview}.
FETAL PLANES is the main cohort, and 2\,677 of its head images have an outline of the skull \cite{headannot}, which we use for head segmentation. These images are also labelled as trans-thalamic, trans-cerebellar, or trans-ventricular, the three brain sub-planes.
HC18 contains only head images, of which 995 are used for head segmentation.
\begin{figure}
\floatconts
{fig:overview} {\caption{Eighteen frozen pretrained models embed fetal ultrasound images of the three biometric planes from four public cohorts. Representational similarity is computed for the 153 pairs of models, and the errors of heads trained on the same embeddings or patch features are compared for the same pairs.}} 
{\includegraphics[width=0.75\linewidth]{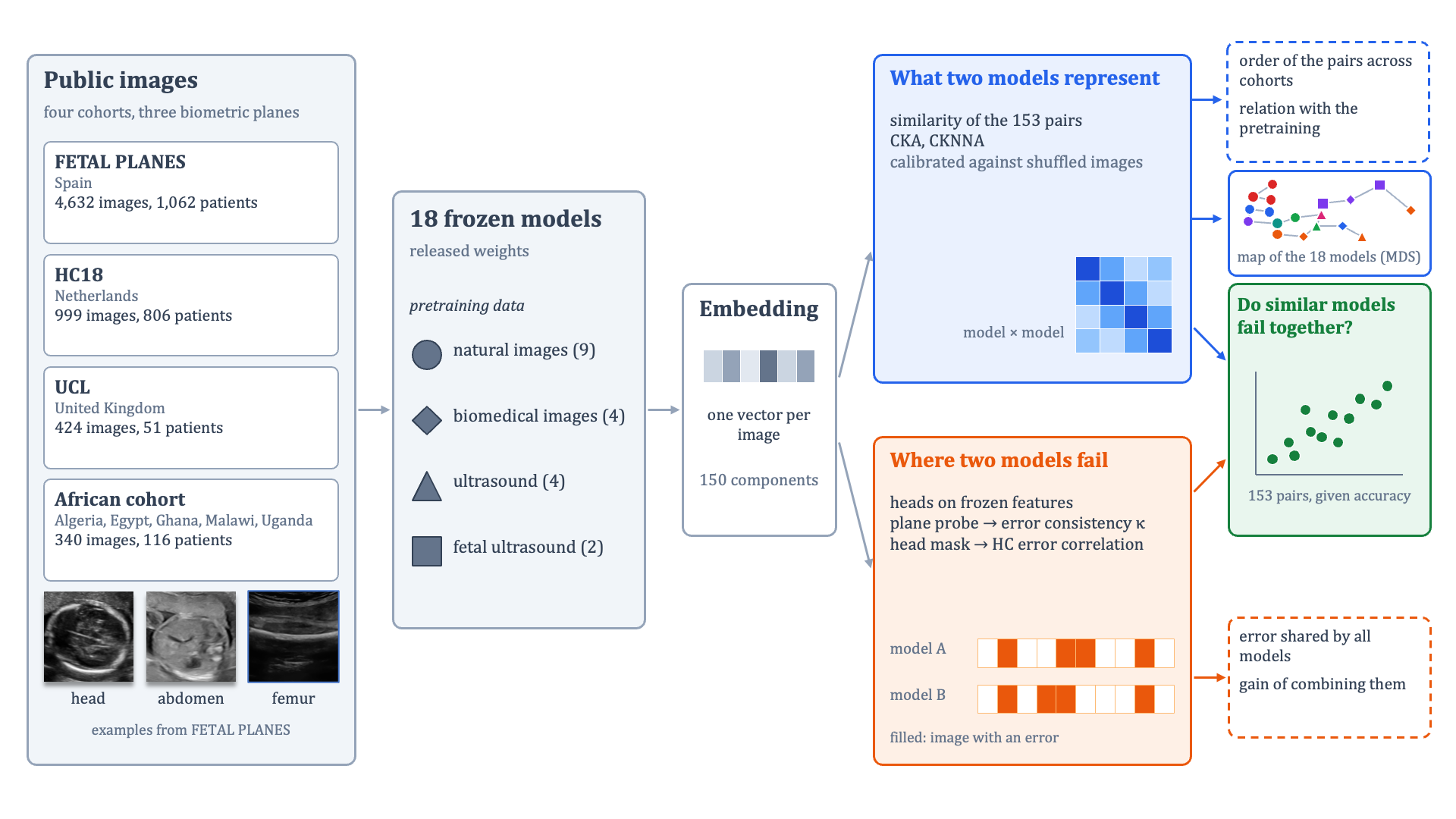}}
\end{figure}

\subsection{Models and embeddings}
\label{sec:probes}

We compare 18 released models (listed in Table~\ref{tab:models}) with frozen weights, spanning convolutional, transformer, and diffusion architectures and differing in their pretraining objectives and data.
Each model is reduced to a single embedding per image, either by its class token or, for models without one, by the spatial mean of its last feature map.
Because a wider embedding inflates similarity scores \cite{groger}, each embedding (256 to 2\,048 dimensions) is standardised per dimension and reduced to its first 150 principal components, separately for each model and each cohort.
The 18 models form $153$ pairs, and every comparison between models in this paper is made over these pairs. Of these, 46 pairs share the category of pretraining data, i.e.\ 36 pairs among the 9 natural-image models, 3 among the 3 biomedical, 6 among the 4 ultrasound and 1 between the 2 fetal ultrasound models, and 19 pairs share the pretraining objective, i.e.\ 6 pairs of language--image models, 6 of segmentation, 3 of supervised classification, 3 of self-distillation and 1 of masked image modelling models. The 6 models pretrained on ultrasound or fetal ultrasound form 15 pairs among themselves and 72 pairs with the other 12 models.

\begin{table}
\floatconts
{tab:models} {\caption{The 18 models, with the model whose weights each released checkpoint started from, as stated by its authors (no parent model: the authors name none).}}
{\footnotesize\setlength{\tabcolsep}{2.1pt}\resizebox{\textwidth}{!}{\begin{tabular}{llllllr}
\toprule
Model & Reference & Architecture & Pretraining objective & Pretraining data & Initialised from & Width\\
\midrule
ResNet50 & \citet{resnet} & ResNet50 & supervised classification & natural & no parent model & 2048\\
ConvNeXt-B & \citet{convnext} & ConvNeXt-B & supervised classification & natural & no parent model & 1024\\
Sup-ViT-B & \citet{vit} & ViT-B/16 & supervised classification & natural & no parent model & 768\\
MAE-B & \citet{mae} & ViT-B/16 & masked image modelling & natural & no parent model & 768\\
DINOv2 & \citet{dinov2} & ViT-S/14 & self-distillation & natural & DINOv2 ViT-g/14 & 384\\
DINOv2-B & \citet{dinov2} & ViT-B/14 & self-distillation & natural & DINOv2 ViT-g/14 & 768\\
CLIP-LAION-B & \citet{clip} & ViT-B/16 & language--image & natural & no parent model & 512\\
SAM & \citet{sam} & ViT-B & segmentation & natural & MAE ViT & 256\\
SD-DIFT & \citet{dift} & U-Net & denoising & natural & Stable Diffusion 2.1 & 1280\\
BiomedCLIP & \citet{biomedclip} & ViT-B/16 & language--image & biomedical & ImageNet ViT-B/16 & 512\\
RAD-DINO & \citet{raddino} & ViT-B/14 & self-distillation & biomedical & DINOv2 ViT-B/14 & 768\\
MedSAM & \citet{medsam} & ViT-B & segmentation & biomedical & SAM ViT-B & 256\\
MOFO & \citet{mofo} & CSWin & segmentation & ultrasound & ImageNet CSWin & 512\\
USFM & \citet{usfm} & ViT-B & masked image modelling & ultrasound & not stated & 768\\
UltraSAM & \citet{ultrasam} & ViT-B & segmentation & ultrasound & SAM ViT-B & 256\\
PanEcho & \citet{panecho} & ConvNeXt-T & multi-task supervised & ultrasound & ImageNet ConvNeXt-T & 768\\
FetalCLIP & \citet{fetalclip} & ViT-L/14 & language--image & fetal ultrasound & CLIP ViT-L/14 & 1024\\
SonoCLIP & \citet{sonoclip} & ViT-L/14 & language--image & fetal ultrasound & CLIP ViT-L/14, 336 px & 1024\\
\bottomrule
\end{tabular}}}
\end{table}

\subsection{Predictions and errors}
\label{sec:errors}

A linear probe \cite{alain} is trained on the frozen representation of each model for the three planes and the three brain sub-planes, and a convolutional head is trained on the frozen patch features for the fetal head mask, from which the head circumference (HC) is measured, under patient-grouped 5-fold cross-validation (Appendix~\ref{app:probes}). To examine whether each model holds information that the others lack, the predictions of the 18 models are combined by a logistic regression on the class probabilities of the probes and by a weighted sum of the segmentation maps, both fitted on the training folds, and compared with the most accurate model and with the unweighted mean of the 18 predictions.

\subsection{Similarity between representations}
\label{sec:compare}

To examine whether the representations agree, we compare all 153 pairs of models on the same images with two measures, one global and one local (Table~\ref{tab:measures}). Each score is calibrated against a permutation reference \cite{groger}, and a pair agrees above chance when its score exceeds it (Appendix~\ref{sec:calibration}).

The global measure is Centred Kernel Alignment (CKA) \cite{cka}, computed with a linear kernel, which compares two models by how alike every pair of images is in their embeddings, i.e.\ by the overall arrangement of all images.
Images that look alike in their pixels are close in the embeddings of any model, which makes two models appear similar even when they share nothing beyond the input \cite{cui}.
We therefore use the deconfounded CKA of \citet{cui}, which removes this input-driven similarity before comparison, with the input described by a greyscale thumbnail of the image downsampled to 64$\times$64 pixels and reduced to 150 components, as the embeddings are.

The local measure is the Centred Kernel Nearest-Neighbour Alignment (CKNNA) of \citet{prh}, which applies the same alignment only to the $k$ nearest neighbours of each image, with $k=n/100$ for $n$ images, and therefore compares which images each model places close together.

\begin{table}
\floatconts
{tab:measures} {\caption{Measures of similarity between two models, for their representations (top) and for their errors (bottom).}}
{\footnotesize\setlength{\tabcolsep}{2.1pt}\begin{tabular}{@{}l>{\raggedright\arraybackslash}p{3.2cm}>{\raggedright\arraybackslash}p{4.7cm}>{\raggedright\arraybackslash}p{3.6cm}@{}}
\toprule
Measure & Compares & Computed from & Reference\\
\midrule
Deconfounded CKA & distances between all images & similarities between images not explained by the pixels & \citet{cka,cui}\\
CKNNA & local neighbourhoods & CKA restricted to the nearest neighbours & \citet{prh}\\
\midrule
Error consistency $\kappa$ & errors of the probes & agreement of the correct and incorrect images beyond what the two accuracies predict & \citet{geirhos}\\
HC error correlation & errors of the segmentation heads & Pearson correlation of the signed HC errors across patients & \\
\bottomrule
\end{tabular}}
\end{table}

\subsection{Comparison between models and between cohorts}
\label{sec:maps}

To display the similarity among the 18 models (Section~\ref{sec:compare}), we draw, for each cohort, a two-dimensional map in which models with similar representations lie close together.
The two-dimensional positions are obtained by non-metric multidimensional scaling \cite{kruskalmds} of the distance $\sqrt{2(1-s)}$, where $s$ is the CKA of two models.
The minimum spanning tree of the same distances \cite{kruskalmst} is drawn on the map, and links each model to its closest models in the full distance matrix.
To compare cohorts, we compute the rank correlation of the 153 values between each pair of cohorts.

We then test whether the similarities are organised by pretraining and not by architecture, which is not tested separately.
Three groupings are compared, i.e.\ the pretraining objective, the category of pretraining data (natural, biomedical, ultrasound or fetal ultrasound, Table~\ref{tab:models}), and pretraining on ultrasound.
For the pretraining objective and the data category, the mean calibrated CKA for pairs that share the grouping is compared with that for pairs that do not share the grouping, with each pair weighted equally.
For pretraining on ultrasound, pairs of models pretrained on ultrasound or fetal ultrasound are compared with pairs of one such model and one model pretrained on natural or biomedical images.
The same comparisons are made with CKNNA.
The comparison of data categories is repeated without the seven pairs that share initial weights or a training recipe (Table~\ref{tab:models}).
Their 95\% intervals are bootstrap intervals over the models, in which 18 models are drawn with replacement, and the group means are recomputed for each pair of distinct drawn models.

\subsection{Relation between the similarity and the errors}
\label{sec:relation}

We examine whether models with more similar representations also make more similar errors, independent of their accuracy and shared pretraining.
Across the 153 pairs, we compute the partial Spearman correlation between representation similarity and error similarity (Table~\ref{tab:measures}), accounting for both models' accuracy and whether they share the pretraining objective and data category.
This correlation is computed for the errors of the plane probes trained on 5\% and 10\% of the patients, the sub-plane probes, and the segmentation heads, with similarity measured on the patch features the heads use. 
For each model, we also test whether the model most similar to it by CKNNA is the one with which it shares the most errors, against the rate expected at random.

\section{Results}
\begin{figure}
\floatconts
{fig:matrices} {\caption{Pairs of models in FETAL PLANES, ordered by pretraining objective, with one quantity below the diagonal and one above. (a) CKA and CKNNA of the final embeddings. (b) Error consistency $\kappa$ and mean balanced accuracy of the sub-plane probes. (c) CKA and CKNNA of the patch features on the head images. (d) HC error correlation and Dice between the masks of the segmentation heads.}}
{\includegraphics[width=0.85\linewidth]{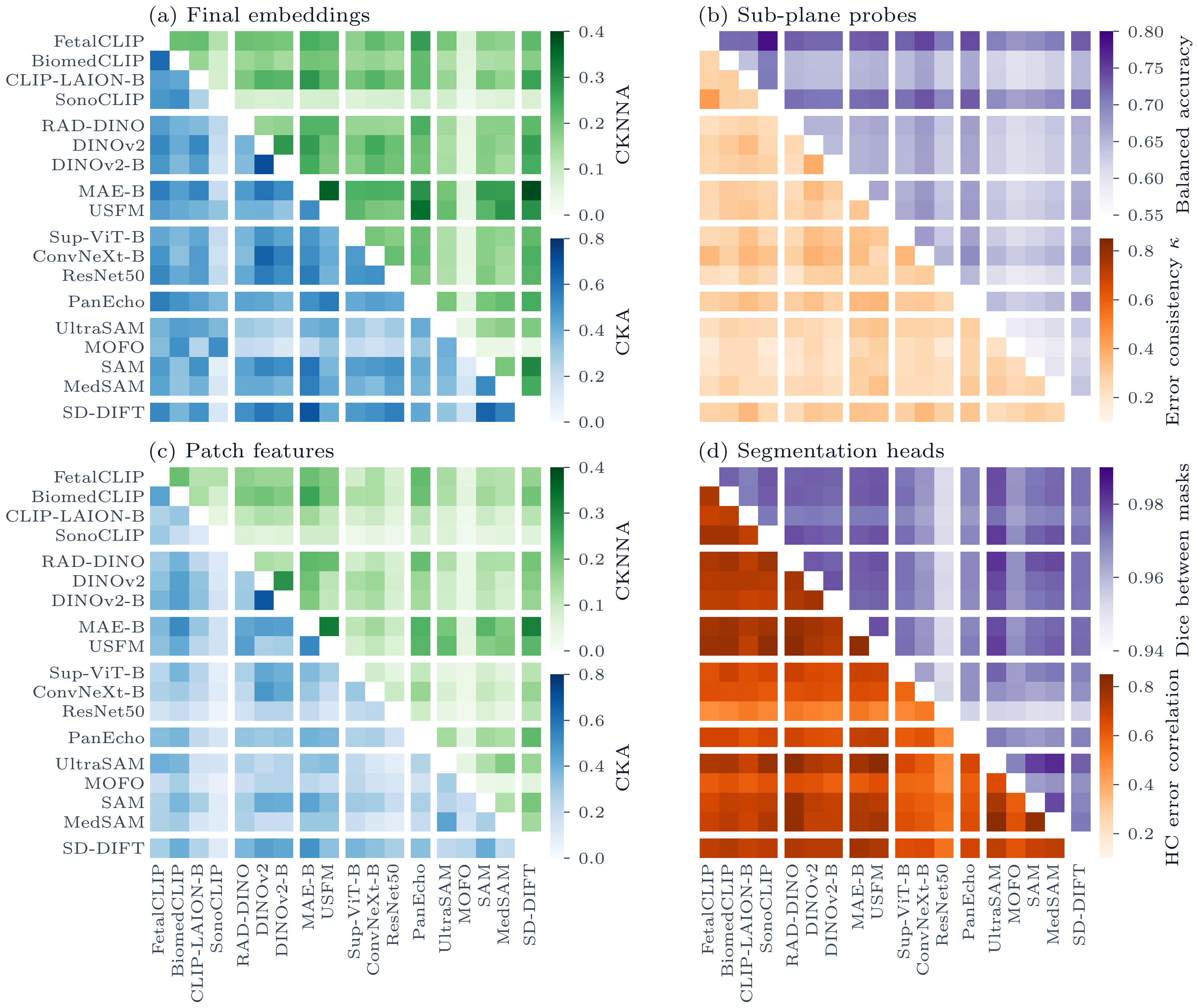}}
\end{figure}
\subsection{Predictions and errors}
\label{sec:res-pred}

The plane probes reach a mean accuracy of 0.98 across the 18 models, the sub-plane probes 0.71 against 0.55 for the largest class, and the head masks a Dice score of 0.95 to 0.98 (Figure~\ref{fig:matrices}(b,d)). On the brain sub-planes, which separate the 18 models, the two models pretrained on fetal ultrasound are the most accurate, FetalCLIP at 0.83 and SonoCLIP at 0.81, whereas the other four models pretrained on ultrasound range from 0.64 for MOFO to 0.73 for PanEcho, around the mean of 0.70 of the natural-image and biomedical models. The errors are not independent across models, with an error consistency of $\kappa=0.21$ [0.19, 0.24] for the plane probes and 0.28 [0.25, 0.30] for the sub-planes, and an HC error correlation of 0.68 [0.66, 0.69] in FETAL PLANES and 0.54 [0.51, 0.57] in HC18. A per-image component common to all models accounts for 0.62 and 0.41 of the HC error variance in the two cohorts, so some images yield large errors regardless of the model.
\begin{table}
\floatconts
{tab:combination}{\caption{Error of a single model and of the combination of the 18 models. Single: mean error of the 18 models. Mean of 18: unweighted mean of their predictions. Fitted: the fitted combination (Section~\ref{sec:errors}). Percentages give the relative improvement over the most accurate model (negative: worse). Intervals are 95\% bootstrap intervals over the patients.}}
{\resizebox{\textwidth}{!}{\begin{tabular}{llllll}
\toprule
Task & Metric & Single & Most accurate & Mean of 18 & Fitted\\
\midrule
HC, FETAL PLANES & Error (mm) $\downarrow$ & 4.01 [3.88, 4.14] & 3.31 [3.17, 3.43] & 3.18 [3.06, 3.30], $+$3.9\% & 3.12 [3.00, 3.24], $+$5.6\%\\
HC, HC18 & Error (mm) $\downarrow$ & 3.52 [3.29, 3.77] & 2.14 [1.92, 2.44] & 2.22 [2.04, 2.42], $-$3.7\% & 1.99 [1.82, 2.20], $+$7.2\%\\
Brain sub-planes & Accuracy $\uparrow$ & 0.71 [0.70, 0.72] & 0.83 [0.81, 0.84] & 0.80 [0.79, 0.82], $-$2.9\% & 0.84 [0.82, 0.85], $+$0.9\%\\
Planes, 5\% & Accuracy $\uparrow$ & 0.833 [0.828, 0.839] & 0.898 [0.893, 0.904] & 0.880 [0.873, 0.886], $-$2.1\% & 0.978 [0.975, 0.981], $+$8.9\%\\
Planes, 10\% & Accuracy $\uparrow$ & 0.917 [0.913, 0.921] & 0.976 [0.973, 0.979] & 0.980 [0.977, 0.983], $+$0.3\% & 0.993 [0.991, 0.995], $+$1.7\%\\
\bottomrule
\end{tabular}}}
\end{table}

\subsection{Similarity between representations}
\label{sec:res-agree}

The mean deconfounded CKA over the 153 pairs in FETAL PLANES is 0.41 [0.35, 0.47] and the mean calibrated CKNNA is 0.17 [0.13, 0.22], and every pair exceeds the permutation reference on both measures (Figure~\ref{fig:matrices}(a,c)). Calibration lowers the mean deconfounded CKA by 0.001 (Appendix~\ref{app:pairs}). The deconfounded CKA ranges from 0.08 for SAM and SonoCLIP to 0.71 for the two DINOv2 models. 

\subsection{Organisation of the similarities}
\label{sec:res-pretraining} \begin{figure} \floatconts {fig:map} {\caption{Map of the 18 models in FETAL PLANES from their CKA distances (Section~\ref{sec:maps}). Two models with more similar representations lie closer together, and the grey lines form the minimum spanning tree of the CKA distances. Colour and the symbol inside each marker indicate the pretraining objective, and marker shape indicates the pretraining data. Dashed outlines mark the groups found in all four cohorts.}} {\includegraphics[width=0.9\linewidth]{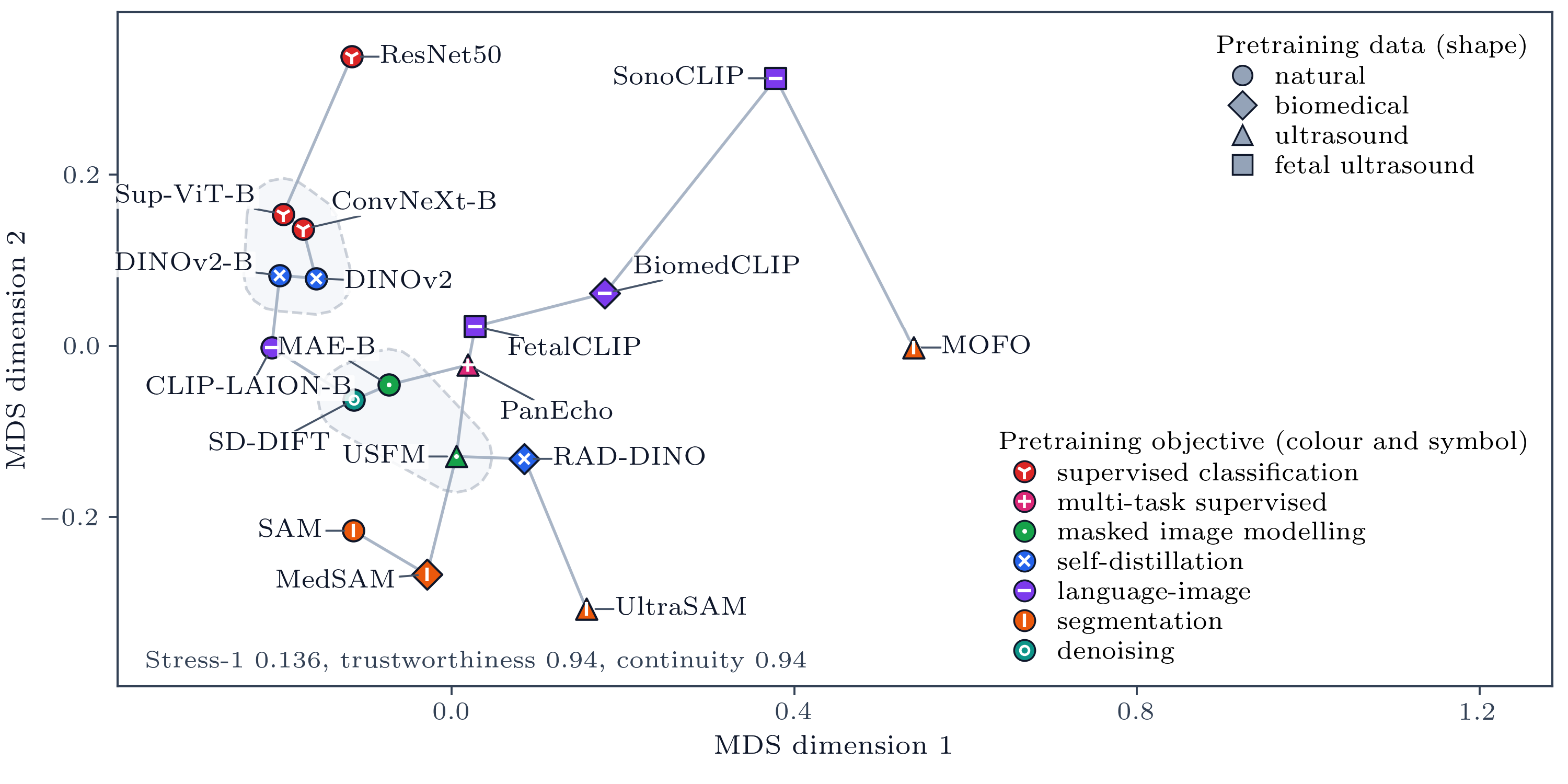}} \end{figure}

In FETAL PLANES, pairs from the same data category (described in Section \ref{sec:probes}) have a mean deconfounded CKA of 0.52 [0.44, 0.57] against 0.37 [0.30, 0.44] for the other pairs, a difference of 0.15 [0.05, 0.25], which remains 0.15 [0.05, 0.24] without the seven pairs that share initial weights or a training recipe (Figure~\ref{fig:map}, Appendix~\ref{app:lineage}). Sharing the objective gives a difference of 0.03 [$-$0.08, 0.14], and pretraining on ultrasound gives 0.07 [$-$0.01, 0.17]. With CKNNA, the differences are 0.06 [0.01, 0.11] for the data category and $-$0.01 [$-$0.06, 0.05] for the objective. The order of the pairs is stable across cohorts, with a rank correlation of at least 0.74.

\subsection{Relation between the similarity and the errors}
\label{sec:res-errors}

Representational similarity is associated with error similarity independently of accuracy and pretraining, with partial correlations of 0.31 to 0.65 for CKNNA and 0.11 to 0.45 for the deconfounded CKA (Table~\ref{tab:relation}, Figure~\ref{fig:matrices}(a,b)). With CKNNA, the relation holds in the UCL and African cohorts, and for the HC errors it appears in the patch features but not in the final embeddings (Figure~\ref{fig:matrices}(c,d)). By CKNNA, the most similar model is also the one sharing the most errors for 11 of the 18 models, and among the three sharing the most for 14, against 1.1 and 3.2 at random.

\begin{table}
\floatconts
{tab:relation}{\caption{Partial Spearman correlation between the representational similarity of two models and the similarity of their errors, given the accuracy, the pretraining objective and the pretraining data. Intervals are 95\% bootstrap intervals over the 18 models.}}
{\footnotesize\begin{tabular}{llll}
\toprule
Errors & Cohort & CKNNA & Deconfounded CKA\\
\midrule
Plane probes, 5\% & FETAL PLANES & 0.62 [0.34, 0.80] & 0.43 [0.15, 0.66]\\
Plane probes, 10\% & FETAL PLANES & 0.52 [0.18, 0.74] & 0.36 [0.05, 0.62]\\
Brain sub-planes & FETAL PLANES & 0.38 [0.15, 0.64] & 0.11 [$-$0.11, 0.41]\\
Plane probes, 5\% & UCL & 0.65 [0.31, 0.79] & 0.39 [0.03, 0.62]\\
Plane probes, 5\% & African & 0.56 [0.15, 0.76] & 0.31 [$-$0.13, 0.61]\\
HC, patch features & FETAL PLANES & 0.31 [0.04, 0.59] & 0.24 [$-$0.04, 0.49]\\
HC, patch features & HC18 & 0.59 [0.09, 0.82] & 0.45 [0.07, 0.68]\\
\bottomrule
\end{tabular}}
\end{table}

\subsection{Combination of the models}
\label{sec:res-combination}

The fitted combination of the 18 models significantly improves on the most accurate model in all five tasks, reducing the HC error by 5.6\% [3.8, 7.4] in FETAL PLANES and 7.2\% [2.6, 12.4] in HC18 (Table~\ref{tab:combination}). The gain is largest with few labels, where the 5\% plane probes reach 0.98, up from 0.90, and on the brain sub-planes, the gain is 0.9\% [$-$0.3, 2.2].

\section{Discussion}

The task performance of the 18 models varies less than their representations. The head masks reach a Dice score of 0.95 to 0.98, and the plane probes a mean accuracy of 0.98, and only the brain sub-planes separate the models, from 0.64 to 0.83, whereas the deconfounded CKA between pairs ranges from 0.08 to 0.71 around a mean of 0.41, such that similar accuracy does not imply a similar representation. The models also differ in what they retain from the images, and not only in how they encode them. A combination improves on its most accurate model only when the other models hold information that this model lacks, and the fitted combination improves on it in all five tasks (Table~\ref{tab:combination}).

Where the representations agree, the errors agree as well. The models make errors on the same images, more so when their representations are similar (Section~\ref{sec:res-errors}). Representational similarity, measured without labels, therefore reveals shared errors that accuracy does not. Accuracy alone shows neither where a representation fails nor whether two models have learned the same representation.

The agreement between two models is mostly associated with a shared category of pretraining data. Pairs from the same data category are more similar than pairs from different categories by 0.15 [0.05, 0.25] in deconfounded CKA, and also in CKNNA (Section~\ref{sec:res-pretraining}). Sharing the objective and pretraining on ultrasound yield differences whose intervals include zero. However, with 18 models, a small effect of either cannot be excluded. The same organisation by data has been reported for chest radiographs and histopathology \cite{tayebi}, and it agrees with the account of \citet{lejepa}, in which the data and the views that a model is trained to treat as equivalent together set its representation. \citet{ciernik} instead found that the objective is the main factor in how consistently natural-image models resemble one another, with the architecture playing a smaller role. Both explanations may hold, with the data shaping what a model can represent, and the objective shaping which of these features it keeps. In publicly available models, where the two change together, the data are associated with the larger part of the similarity.
A shared modality, however, is not sufficient for a shared representation, since the six models pretrained on ultrasound are distributed across the map (Figure~\ref{fig:map}), possibly because their pretraining sets differ in organ, view, and size.
For a combination, models pretrained on different data categories differ most in their representations and are therefore the candidates most likely to hold complementary information, although whether they yield larger gains was not tested here.

The Platonic Representation Hypothesis \cite{prh} states that representations converge as models become larger and more capable, whatever their architecture, objective, or data. With the images fixed and models of similar capability, every pair agrees more than expected when the images are shuffled, which is consistent with the hypothesis. However, the agreement is partial and follows the pretraining data, and these models have therefore not converged. The gain of the fitted combination over the most accurate model points in the same direction, since models with a shared representation would contain no information that the others lack. \citet{lejepa} show that full agreement is attainable in an idealised setting, for models trained on paired observations of the same scene. 

The agreement depends on the granularity at which it is measured, since the local CKNNA relates more to shared errors than the global CKA across all seven settings in Table~\ref{tab:relation}. One possible explanation is that an error depends on the few images close to the decision boundary, and therefore on the local neighbourhoods that CKNNA compares, whereas CKA weighs the arrangement of all images equally. Both measures nevertheless show the same organisation by pretraining data.
\\
\textbf{Limitations }In public models, the pretraining data and the objective change together, and pretraining a single architecture with each objective on each data category would separate their effects. The tasks examined here are standard, with plane classification and head segmentation close to saturation, and harder tasks, such as detecting fetal anomalies, would test whether differences between representations also lead to differences in accuracy. The models studied here also have similar capability, and models with a wider range of capability would test the main prediction of the Platonic Representation Hypothesis in fetal ultrasound. Each measure yields a similarity value for each pair of models, indicating how similar the two representations are but not what they share. Comparing the models layer by layer and splitting each representation into a shared part and a model-specific part would show which image properties the models share, and, applied to models pretrained under control, which of these come from the data and which from the objective. More generally, methods that interpret what a representation encodes are needed alongside measures of how similar two representations are.

\section{Conclusion}

In our experiments, foundation models applied to fetal ultrasound have not converged to the same representation. Models that achieve similar accuracy on standard tasks encode images differently. Their agreement aligns more with the pretraining data than with the objective, and models with more similar representations fail on the same images. Combining the models still improves on the most accurate one, since the models hold different information. Accuracy alone does not show what a model has learned. Comparing the representation of a new model with those of existing models therefore shows what it adds to them.

\midlacknowledgments{This work was supported by MICIU/AEI/10.13039/501100011033 and by ESF+ through grants PID2023-149959OA-I00, RYC2022-035960-I and RYC2022-035469-I. It was also supported by the Galician Ministry for Education, Universities and Professional Training and by the ERDF ``A way of making Europe'' through the grants Galician Research Centre Accreditation 2024--2027 (ED431G-2023/04), Reference Competitive Group Accreditation 2026--2029 (ED431C 2026/52) and Predoctoral Research Grant ED481A-2023-121.}

\bibliography{refs}
\newpage
\appendix

\section{Models that share weights or a training recipe}
\label{app:lineage}

Seven of the 153 pairs share initial weights or a training recipe, i.e.\ the three pairs of the SAM family (SAM, MedSAM and UltraSAM), the three pairs of the DINOv2 family (DINOv2, DINOv2-B and RAD-DINO), and CLIP-LAION-B with FetalCLIP, which starts from a CLIP checkpoint. Removing these seven pairs leaves the organisation of the similarities by the pretraining data in place. In FETAL PLANES, the mean deconfounded CKA of the same-data pairs is 0.519 over all 153 pairs and 0.515 without the seven pairs, that of the different-data pairs is 0.367 and 0.364, and the difference is 0.15 [0.05, 0.25] and 0.15 [0.05, 0.24], with 95\% bootstrap intervals over the 18 models.

\section{Training of the probes and of the segmentation heads}
\label{app:probes}\label{app:seghead}

Table~\ref{tab:training} gives the settings.
The components of a model are fitted on all images of the cohort without labels, such that the images of the held-out fold contribute to them but their labels do not.
The learning rate and the weight decay of the heads are selected within each fold on 20\% of the patients in the training folds, using the highest mean Dice coefficient across the 18 models.
With one setting selected per cohort, the Dice coefficient of a model changes by at most 0.0002 and its mean absolute HC error by at most 0.08 mm. The HC errors of each model are averaged across its three training runs. The probes applied to the UCL and African cohorts are trained on FETAL PLANES, with the components fitted on FETAL PLANES.

\begin{table}[!htb]
\floatconts
{tab:training} {\caption{Settings of the probes, the segmentation heads and their fitted combinations. The folds are patient-grouped and the same for all models.}}
{\footnotesize\setlength{\tabcolsep}{3pt}\begin{tabular}{l>{\raggedright\arraybackslash}p{4.9cm}>{\raggedright\arraybackslash}p{5.6cm}}
\toprule
& Plane probes & Segmentation heads\\
\midrule
Input & 150 components, standardised on the training folds & frozen patch features, standardised per channel on the training folds\\
Model & multinomial logistic regression, $L_2$ penalty $C=0.1$, no class weights & $1\times1$ convolution to 64 channels, two blocks of $3\times3$ convolution, batch normalisation and ReLU, $1\times1$ convolution to one channel\\
Training & L-BFGS, at most 2\,000 iterations & AdamW, 30 epochs, batch size 16, learning rate $10^{-3}$ or $3\times10^{-4}$, weight decay $10^{-4}$ or $10^{-2}$, three seeds\\
Output & class probabilities & map upsampled to $224\times224$ pixels, mapped to the original image and thresholded at 0.5\\
Loss & cross-entropy & binary cross-entropy plus soft Dice loss\\
Few labels & 10\% and 5\% of the patients, five draws & --\\
Fitted combination & multinomial logistic regression on the class probabilities of the 18 probes, fitted on the other folds & weighted sum of the logits of the 18 maps and a bias, fitted on the other folds, applied to the mean map of the three trainings\\
\bottomrule
\end{tabular}}
\end{table}
\FloatBarrier
\section{Similarity between models}
\label{app:pairs}

Table~\ref{tab:agreement} gives the mean similarity before and after calibration, and Table~\ref{tab:robust} the checks of the similarity.
The Procrustes similarity \cite{ding} is a second global measure, computed after one embedding is rotated onto the other such that the squared distance between the two embeddings of the same images is smallest.
The number of nearest neighbours is $k=n/100$, rounded to the nearest integer, which is the ratio of \citet{prh} and \citet{groger}.
For the deconfounded CKA, the similarity matrix of each model and that of the image are computed with a linear kernel, one coefficient per model is fitted, and the negative eigenvalues of the adjusted matrix are set to zero, as in \citet{cui}, with the deconfounding repeated inside each permutation of the calibration.
The image accounts for a median share of 0.08-0.14 in the similarity matrix of a trained model.
In HC18, UCL and the African cohort, the mean calibrated deconfounded CKA is 0.40 [0.34, 0.46], 0.34 [0.29, 0.39] and 0.37 [0.31, 0.44], and all 153 pairs exceed the permutation reference in FETAL PLANES and HC18, where one image per patient is used.
With other numbers of components or neighbours, the partial correlations of Section~\ref{sec:res-errors} change by at most 0.06.

\begin{table}[!htb]
\floatconts
{tab:agreement} {\caption{Mean similarity over the 153 pairs of models, before and after calibration. A higher value indicates a higher similarity ($\uparrow$).}}
{\begin{tabular}{lrrrr}
\toprule
& \multicolumn{2}{c}{FETAL PLANES} & \multicolumn{2}{c}{HC18}\\
Measure & Before & After & Before & After\\
\midrule
Deconfounded CKA $\uparrow$ & 0.41 & 0.41 & 0.40 & 0.40\\
CKA, input not removed $\uparrow$ & 0.46 & 0.46 & 0.49 & 0.49\\
Procrustes similarity $\uparrow$ & 0.54 & 0.46 & 0.56 & 0.46\\
CKNNA $\uparrow$ & 0.18 & 0.17 & 0.12 & 0.12\\
\bottomrule
\end{tabular}}
\end{table}

\begin{table}[!htb]
\floatconts
{tab:robust} {\caption{Checks of the similarity of the 153 pairs of models in FETAL PLANES. Mean: mean calibrated similarity. Rank: rank correlation between the order of the pairs in the check and the order in the main text. Above: pairs above the permutation reference.}}
{\footnotesize\setlength{\tabcolsep}{4pt}\begin{tabular}{llccc}
\toprule
Check & Measure & Mean & Rank & Above\\
\midrule
Input not removed & CKA & 0.46 & 0.98 & 153\\
Brain plane only & CKA & 0.41 & -- & 153\\
Abdomen plane only & CKA & 0.37 & -- & 153\\
Femur plane only & CKA & 0.31 & -- & 153\\
50, 100 or 200 components & Procrustes & -- & $\geq$0.98 & --\\
$k=n/200$ or $n/50$ & CKNNA & -- & $\geq$0.97 & --\\
\bottomrule
\end{tabular}}
\end{table}
\section{Calibration against a permutation reference}
\label{sec:calibration}
Two unrelated representations still obtain a similarity score above zero, and we therefore calibrate each score against a permutation reference, following \citet{groger}.
For each pair of models, the embeddings of one model are shuffled, such that each image is compared with the embedding of a different image in the other model, and the score is recomputed.
Repeated 200 times, this yields the expected scores when the two models do not represent the same images.
The threshold $\tau$ is the 95th percentile of these 200 scores and the observed score $s$, and a pair agrees above the permutation reference when $s$ exceeds $\tau$.
The calibrated score $\max((s-\tau)/(1-\tau),0)$ is zero for a pair at or below the reference and one for identical representations.
In FETAL PLANES and HC18, the scores are computed from a single image per patient because patient images are correlated, which would make the reference too low. In UCL and the African cohort, one image per patient would leave only 51 and 116 images, and the scores are therefore computed on all images, such that their calibrated values describe the similarity without a valid test against the reference.

\end{document}